\documentclass[10pt,twocolumn,letterpaper]{article}
\usepackage[pagenumbers]{cvpr}
\usepackage[T1]{fontenc}
\usepackage{array,longtable,bm}
\usepackage{microtype}
\definecolor{cvprblue}{rgb}{0.21,0.49,0.74}
\usepackage[pagebackref,breaklinks,colorlinks,allcolors=cvprblue]{hyperref}
\hypersetup{pdfauthor={},pdftitle={Towards Consistent Joint Visual–Trajectory Prediction for Surgical World Modeling}}
\usepackage[capitalize]{cleveref}

\title{Towards Consistent Joint Visual--Trajectory\\
Prediction for Surgical World Modeling}

\author{%
  Weiliang Huang$^{1,*}$ \quad Huanrong Liu$^{1,*}$ \quad Chengqin Wu$^{1}$ \quad Bob Zhang$^{1,\dagger}$\\
  Yun Gu$^{2}$ \quad Qi Dou$^{3}$ \quad Guy Rosman$^{4,\dagger}$ \quad Qingbiao Li$^{1,\dagger}$\\[5pt]
  {\normalsize $^{1}$University of Macau \qquad $^{2}$Shanghai Jiao Tong University}\\
  {\normalsize $^{3}$The Chinese University of Hong Kong \qquad $^{4}$Duke University}\\[3pt]
  {\small $^{*}$\,Co-first authors \qquad $^{\dagger}$\,Co-corresponding authors}%
}
\hypersetup{
  pdfauthor={Weiliang Huang, Huanrong Liu, Chengqin Wu, Bob Zhang, Yun Gu, Qi Dou, Guy Rosman, Qingbiao Li},
  pdfsubject={Preprint}
}

\begin{document}
\maketitle
\NewCommandCopy{\linkedref}{\ref}
\RenewDocumentCommand{\ref}{s m}{\linkedref{#2}}
\begin{abstract}
Effective surgical motion planning requires jointly anticipating future visual states and instrument trajectories, together with an explicit causal relationship between the predicted motion plan and the generated visual future. Existing surgical world models typically treat video generation and trajectory prediction as separate objectives or provide limited evidence that predicted trajectories meaningfully affect visual dynamics. To solve this problem, we propose a joint visual--trajectory prediction framework that establishes an explicit trajectory-to-visual pathway through spatially grounded motion conditioning. The framework transforms predicted trajectories into temporally aligned spatial representations and associates them with observed local appearance to guide future visual dynamics. We further introduce a visual--trajectory causal evaluation framework that measures local visual responses at spatial positions and time steps associated with instrument trajectories. Trajectory-Grounded Motion Alignment (TrajAlign) and Trajectory-Grounded Response Gain (TrajGain) characterize the directional consistency and relative strength of these responses, enabling quantitative assessment of how trajectory conditioning influences future visual dynamics. Experiments demonstrate improved trajectory accuracy and visual--trajectory consistency while maintaining competitive visual quality. Controlled response analysis provides quantitative evidence that trajectory conditioning induces directionally consistent changes in local visual motion, making the trajectory--visual relationship both explicit and measurable.
\end{abstract}

\section{Introduction}
Anticipating future instrument motion is fundamental to surgical motion planning. In surgery, however, an instrument trajectory is not meaningful in isolation: its execution is accompanied by localized tissue deformation, occlusion, appearance changes, and interactions with surrounding anatomy. A useful surgical world model should therefore predict not only where an instrument is likely to move, but also how the visual scene will evolve accordingly. More importantly, the predicted motion plan should have a causal relationship with the generated visual future, such that changes in the planned trajectory lead to corresponding changes in future visual dynamics. Jointly modeling these two futures provides a unified basis for forecasting both the intended motion and its potential visual consequences.

Motivated by this goal, recent approaches toward surgical world-action modeling have begun to explore motion planning and visual-future prediction within a unified predictive framework. SurgSora and SAW generate future surgical scenes conditioned on prescribed motion cues or tool-tip trajectories, demonstrating the potential of action-guided visual prediction \citep{chen2025surgsora,rapuri2026saw}. Preliminary surgical world-action modeling further predicts future instrument trajectories and visual states jointly from observed surgical history \citep{huang2026towards}. 

\begin{figure}[t]
    \centering
    \includegraphics[width=\linewidth]{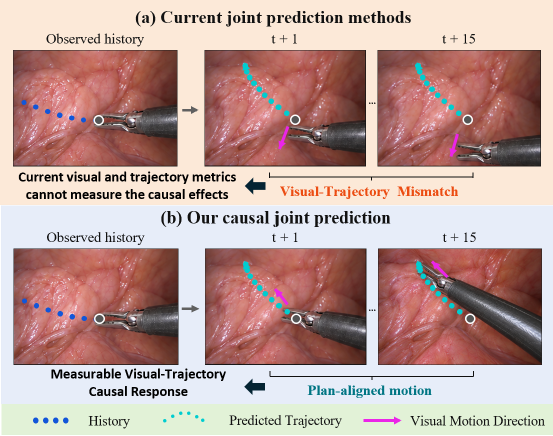}
    \caption{
    Motivation for trajectory-grounded joint prediction.
    (a) A joint prediction baseline exhibits a mismatch between
    its predicted trajectory and visual motion.
    (b) Our framework generates plan-aligned motion.
    }
    \label{fig:motivation}
    
\end{figure}

However, these advances have not yet established a reliable causal
relationship between predicted trajectories and future visual dynamics,
which is essential for assessing candidate motions and anticipating
risks in robot-assisted interventions.
In controllable generation, the trajectory is externally supplied rather than inferred as a motion plan; in joint forecasting, visual states and trajectories may be produced as parallel outputs from the same history without requiring one to influence the other. Consequently, a model can generate a plausible future video and an accurate trajectory while the two predictions remain behaviorally disconnected, as illustrated in \autoref{fig:motivation}. Existing evaluations reinforce this ambiguity by assessing visual quality and trajectory accuracy separately, without testing whether interventions on the predicted trajectory induce spatially corresponding changes in the generated future \citep{liu2026surgwmbench}. 

Establishing this relationship is particularly important in surgery,
where exploratory instrument actions can damage tissue, limiting
opportunities to collect intervention data and correct model errors
through physical trial and error.
This setting raises three key challenges.
First, an instrument trajectory is sparse and low-dimensional,
whereas surgical images are dominated by complex anatomy and appearance.
Small tip displacements can nevertheless alter local tissue contact,
deformation, and occlusion.
The trajectory condition must therefore be spatially grounded
to capture these localized consequences.
Second, evaluating candidate motions before execution requires
a measurable relationship between trajectory changes and visual responses.
Accurate predictions of both outputs alone do not establish this relationship,
and standard visual-quality and trajectory-error metrics do not quantify
the location or strength of the induced response.
Third, the two prediction objectives must be jointly optimized
so that visual-future learning improves trajectory prediction
and predicted trajectories guide visual generation,
while preserving the pretrained video prior.

To address these challenges, we propose a causal visual--trajectory joint prediction framework for surgical motion planning. Given historical surgical frames and instrument positions, a history-only planner first predicts the future instrument trajectory. Instead of treating this trajectory as a global condition or an independent output, we transform it into temporally aligned spatial conditions, bind them to local appearance from the observed scene, and inject them into multiple stages of a pretrained video generator. This establishes an explicit trajectory-to-visual pathway through which the predicted plan guides local future dynamics. A differentiable joint-learning path further allows visual-future prediction to provide feedback to trajectory planning. We additionally introduce a visual--trajectory causal evaluation scheme that estimates instrument motion in generated futures using calibrated ROI dense optical flow. Two metrics, Trajectory-Grounded Motion Alignment (TrajAlign) and Trajectory-Grounded Response Gain (TrajGain), compare this motion with the predicted trajectory to measure whether and to what extent it follows the planned direction.

Experimental results demonstrate the advantages of joint prediction of future surgical videos and instrument trajectories. Spatially grounded trajectory conditioning produces measurable plan-aligned visual motion with minimal visual-quality cost, while differentiable joint learning improves trajectory planning through visual-future prediction. 

Our main contributions are summarized as follows:

\begin{enumerate}
\item We propose a surgical visual-trajectory joint prediction architecture based on spatially grounded trajectory conditioning, enabling future visual states and instrument trajectories to be predicted within a unified framework while establishing an explicit spatial correspondence between planned trajectories and visual dynamics.

\item We introduce a causal evaluation framework for visual--trajectory relationships, which combines controlled trajectory interventions with localized motion-response measurement to assess whether and to what extent trajectory conditions induce plan-aligned changes in generated visual futures.

\item Experimental results demonstrate that the proposed method achieves promising joint prediction of future surgical videos and instrument trajectories. Joint learning improves trajectory planning, while spatially grounded trajectory conditioning significantly strengthens plan-aligned local motion at only a minimal cost to visual quality.
\end{enumerate}

\section{Related Work}

\subsection{Surgical World Models and Joint Prediction}

Surgical world models increasingly connect future visual prediction
with instrument motion.
SurgSora generates surgical videos from an initial image and
user-specified motion cues using object-aware appearance features
and optical-flow guidance~\citep{chen2025surgsora}.
SAW conditions generation on language, scene appearance, tissue
affordance masks, and tool-tip trajectories~\citep{rapuri2026saw},
while Cosmos-H-Surgical-Simulator uses robot kinematics to condition
a pretrained surgical video model~\citep{nelson2026open}.
These methods provide a foundation for generating visual futures
under provided motion conditions.

Joint prediction additionally requires inferring future motion
alongside visual evolution.
VideoVLA jointly predicts actions and future visual outcomes for
robotic manipulation~\citep{shen2026videovla}.
In surgery, preliminary world-action modeling jointly forecasts
visual states and instrument trajectories using a shared encoder
and separate prediction heads~\citep{huang2026towards}.
Beyond joint prediction, \citet{rezende2020causally} study whether
learned models correctly predict the consequences of action
interventions, highlighting the importance of causal correctness
for model-based planning.
In surgical joint prediction, we examine how and to what extent
intervening on a predicted trajectory changes local visual dynamics.
Our framework connects these predictions through differentiable
spatial conditioning, enabling visual feedback to trajectory
learning, while paired interventions quantify the direction
and strength of the induced visual response.

\subsection{Trajectory-Conditioned Video Generation and Evaluation}

Trajectory-conditioned video generation studies how spatial motion
instructions guide visual synthesis.
DragNUWA combines text, image, and trajectory conditions through
multiscale motion guidance~\citep{yin2023dragnuwa}.
DragAnything associates trajectory controls with object appearance
using entity representations and spatial Gaussian
maps~\citep{wu2024draganything}.
Tora encodes motion into spatiotemporal representations and
injects them into diffusion transformer blocks~\citep{zhang2025tora}.
Building on these ideas, our approach uses response-guided temporal
alignment and local observed appearance to connect predicted
surgical trajectories with future video features.

Evaluation considers both visual quality and adherence to motion
conditions. VBench measures visual and temporal
quality~\citep{huang2024vbench}, while trajectory-controlled generation
also assesses errors between generated and reference object
trajectories~\citep{wu2024draganything}.
SurgWMBench evaluates surgical trajectory prediction and stability
under rollout or input perturbations~\citep{liu2026surgwmbench}.
We complement these evaluations by measuring local visual motion
along the instrument trajectory. TrajAlign and TrajGain characterize
directional agreement and relative projected magnitude; paired
trajectory interventions with fixed history and generation noise
further quantify the direction and strength of the induced visual
response.

\section{Method}

\subsection{Task Definition}
Let \(I^{\mathrm h}=(I_1,\ldots,I_{T_{\mathrm h}})
\in\mathbb{R}^{T_{\mathrm h}\times H\times W\times 3}\) denote the observed RGB frames, 
and \(Q^{\mathrm h}=(q_1,\ldots,q_{T_{\mathrm h}})
\in\mathbb{R}^{T_{\mathrm h}\times 2}\) the corresponding instrument-tip coordinates, 
with horizontal and vertical positions normalized by image width and height. 
The superscript \(\mathrm h\) denotes history. 
Given these observations, we predict a future trajectory 
\(\widehat{P}\in\mathbb{R}^{T_{\mathrm f}\times 2}\) 
and future frames 
\(\widehat{I}^{\mathrm f}\in\mathbb{R}^{T_{\mathrm f}\times H\times W\times 3}\), 
where \(\mathrm f\) denotes future. 
We use \(T_{\mathrm h}=5\), \(T_{\mathrm f}=15\), 
and \(H\times W=288\times512\). 
The predictions are coupled through
\begin{equation}
    \widehat{P}=f_{\psi}(Q^{\mathrm h}), 
    \quad
    \widehat{I}^{\mathrm f}
    =G_{\theta}(I^{\mathrm h},\widehat{P};\epsilon),
\end{equation}
where \(f_{\psi}\) and \(G_{\theta}\) are the trajectory predictor 
and video generator, respectively. 
The latent noise tensor \(\epsilon\) has independent standard Gaussian entries 
and matches the generator's latent-state dimensions. 
During joint training, video prediction gradients propagate through 
the trajectory-conditioning pathway to optimize \(f_{\psi}\) 
alongside trajectory supervision.

\begin{figure*}[t]
    \centering
    \includegraphics[width=0.9\textwidth]{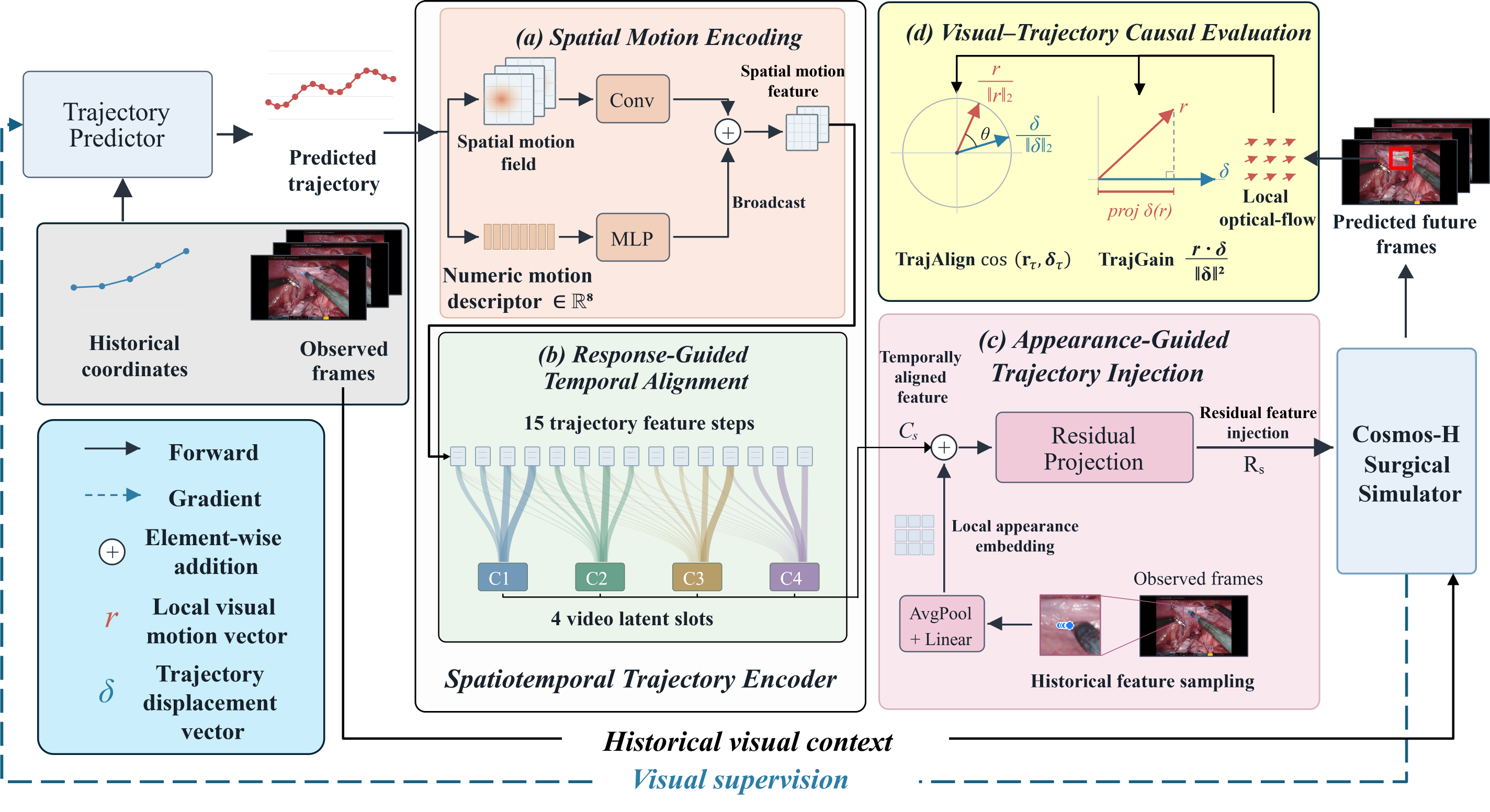}
    \caption{
    Overview of the proposed framework.
Predicted trajectories undergo spatial motion encoding and
response-guided temporal alignment, then combine with historical
appearance to condition future video prediction.
Visual supervision guides trajectory learning, while TrajAlign
and TrajGain quantify visual--trajectory alignment and response strength.
    }
    \label{fig:framework}
    
\end{figure*}

\subsection{Overview}

Built on Cosmos-H-Surgical-Simulator~\citep{nelson2026open},
our framework uses instrument-tip trajectories as a spatial and
temporal reference for local visual dynamics in surgical scenes.
Our working assumption is that visual responses to instrument motion
can be assessed near the tip's trajectory, while their appearance
depends on the observed instrument and surrounding tissue.
This motivates representing predicted trajectories as spatial motion
fields and associating them with local historical appearance.
Because video compression changes the temporal correspondence,
we align these fields with latent slots using measured
frame-to-latent responses.
Together, these modifications connect predicted motion to
corresponding future video features through a differentiable pathway,
allowing visual supervision to guide trajectory learning.
To assess the resulting trajectory-to-visual influence, we measure
local optical flow along the trajectory and use paired interventions
to quantify the direction and strength of changes in visual motion.

As illustrated in \autoref{fig:framework}, our framework comprises the following components: a trajectory predictor, a spatiotemporal trajectory encoder, and an appearance-guided trajectory injection. The predictor estimates future instrument-tip positions from historical coordinates. The encoder converts these positions and their displacements into temporally aligned spatial features. The generator combines these features with local appearance from the observed scene to synthesize future frames. During joint training, the trajectory predictor learns from both trajectory accuracy and its contribution to future video prediction, coupling the two tasks through a shared learning objective.

Beyond joint prediction, we aim to quantify the causal influence of trajectory conditioning on future visual dynamics by measuring local motion at corresponding positions and time steps along the instrument trajectory. We introduce TrajAlign and TrajGain to characterize the directional consistency and relative strength of the resulting visual response.

\subsection{Trajectory Prediction}
The trajectory predictor represents historical instrument motion using
both positions and their temporal changes. A Transformer encoder--decoder
processes these representations to predict future displacements, which
are accumulated from the last observed tip position to reconstruct the
future trajectory. This trajectory serves as a differentiable condition
for video prediction, enabling visual feedback to complement trajectory
supervision during joint training. Supplementary Sec.~\ref*{app:trajectory_prediction}
details the input representation and prediction architecture.

\subsection{Spatiotemporal Trajectory Encoding}
A trajectory condition must specify both \textbf{where motion should occur} 
and \textbf{how it should evolve over time}. However, combining trajectory points 
before spatial encoding can merge distinct locations and displacements into an ambiguous condition. 
We therefore encode each trajectory step separately before aligning the resulting features 
with the compressed video timeline.

Let \(P=(p_1,\ldots,p_{T_{\mathrm f}})\) denote the conditioning trajectory, 
with \(p_0=q_{T_{\mathrm h}}\) anchoring it to the last observed tip position. 
For each step, we define the displacement 
\(d_\tau=p_\tau-p_{\tau-1}\) and construct a numerical descriptor
\begin{equation}
\begin{gathered}
    a_\tau=
    \left[
        p_\tau,\;
        d_\tau,\;
        \|d_\tau\|_2,\;
        \sin\omega_\tau,\;
        \cos\omega_\tau,\;
        m
    \right]
    \in\mathbb{R}^8,
    \\
    \omega_\tau=
    \frac{2\pi(\tau-1)}{T_{\mathrm f}},
\end{gathered}
\end{equation}
where the sinusoidal terms encode temporal position and 
\(m\in\{0,1\}\) indicates whether a trajectory condition is present. 

To connect trajectory coordinates with spatial video features, we map each trajectory point onto the backbone's feature grid. We use a Gaussian kernel centered at \(p_\tau\) to distribute its motion condition over a local neighborhood, providing a smooth spatial representation that remains differentiable with respect to the trajectory position. The resulting map \(g_\tau\) weights the displacement components and magnitude, forming the spatial motion field:
\begin{equation}
    S_\tau
    =
    m\left[
        g_\tau,\;
        d_\tau^x g_\tau,\;
        d_\tau^y g_\tau,\;
        \|d_\tau\|_2 g_\tau,\;
        m g_\tau
    \right]
,
\end{equation}
where \(S_\tau\in\mathbb{R}^{5\times H_\ell\times W_\ell}\) and \(H_\ell\times W_\ell\) is the feature-grid resolution. 
A convolutional encoder processes these spatial motion fields, while an MLP encodes 
the numerical descriptor:
\begin{equation}
    E_\tau
    =
    \operatorname{Conv}(S_\tau)
    +
    \operatorname{Broadcast}\!\left(
        \operatorname{MLP}(a_\tau)
    \right).
\end{equation}
The resulting feature \(E_\tau\) associates each step's position, motion, 
and temporal identity before temporal aggregation.

Furthermore, the video VAE compresses the temporal dimension, so trajectory
steps and video latent slots do not have a one-to-one correspondence.
We establish this correspondence through an offline frame-replacement
probe of the frozen video encoder using a training clip. Each future
frame is individually replaced with its preceding frame, while all other
frames remain unchanged. We measure the response $\rho_{s\tau}$ as the
mean absolute difference between the original and perturbed encoded
features within future latent slot $s$, averaged over channels and
spatial locations. These responses define the support mask
$M_{s\tau}=\mathbf{1}[\rho_{s\tau}>0]$ and initial aggregation weights
$\pi_{s\tau}=\rho_{s\tau}/\sum_{j=1}^{T_{\mathrm f}}\rho_{sj}$.
The measured supports overlap, allowing each latent slot to incorporate
multiple trajectory steps.

We keep $M$ and $\pi$ fixed and shared across samples. A learnable
resampler refines the weights within this measured support, aligning
fifteen future trajectory steps with four future latent slots:
\begin{equation}
    A_{s\tau}
    =
    \frac{
        M_{s\tau}\pi_{s\tau}\exp(\ell_{s\tau})
    }{
        \sum_{j=1}^{T_{\mathrm f}}
        M_{sj}\pi_{sj}\exp(\ell_{sj})
    },
    \quad
    C_s
    =
    \sum_{\tau=1}^{T_{\mathrm f}}
    A_{s\tau}E_\tau,
\end{equation}
where $\ell_{s\tau}$ are learnable logits initialized to zero, and $C_s$
is the spatial trajectory feature aligned with latent slot $s$.
Thus, the aggregation starts from the measured response weights and
adapts during training while preserving their temporal support.
Because spatial encoding precedes this aggregation, each trajectory
step contributes its encoded location and motion to the corresponding
latent slots. The aligned features $C_s$ are subsequently used to
condition future video generation.

\subsection{Appearance-Guided Trajectory Injection}

The aligned trajectory features describe where and how motion should occur. 
To connect this geometry with the observed scene, we extract local appearance 
around the last observed instrument tip. At each selected backbone layer \(l\), 
we bilinearly sample a \(3\times3\) neighborhood centered at \(q_{T_{\mathrm h}}\) 
from the last historical latent slot \(H_{\mathrm h}^{(l)}\). 
The sampled features are averaged and projected into an appearance descriptor:
\begin{equation}
    b^{(l)}
    =
    W_{\mathrm a}^{(l)}
    \operatorname{AvgPool}\!\left(
        \operatorname{Sample}_{3\times3}
        \bigl(
            H_{\mathrm h}^{(l)},
            q_{T_{\mathrm h}}
        \bigr)
    \right).
\end{equation}

We broadcast this descriptor across the spatial grid and combine it with each 
aligned trajectory feature \(C_s\). Two pointwise projections with a SiLU 
activation produce a residual condition:
\begin{equation}
\begin{gathered}
    R_s^{(l)}
    =
    W_{\mathrm o}^{(l)}
    \operatorname{SiLU}\!\left(
        W_{\mathrm f}^{(l)}
        \left[
            C_s
            +
            \operatorname{Broadcast}\!\left(b^{(l)}\right)
        \right]
    \right),
    \\
    \widetilde{H}_s^{(l)}
    =
    H_s^{(l)}
    +
    R_s^{(l)},
\end{gathered}
\end{equation}
where \(W_{\mathrm f}^{(l)}\) fuses motion and appearance features, and 
\(W_{\mathrm o}^{(l)}\) projects them to the backbone's feature dimension. 
The residual is added only to future latent slots, at four layers distributed 
across the backbone. We initialize the output projection \(W_{\mathrm o}^{(l)}\) 
to zero so that the added pathway initially preserves the pretrained computation. 
Together with the global trajectory condition, these residual features guide 
future video generation using both trajectory geometry and local visual context.

\subsection{Visual--Trajectory Causal Evaluation}

We evaluate the causal influence of trajectory conditioning on future visual dynamics, 
examining both how generated motion follows the trajectory and how strongly it responds 
to trajectory conditions. To connect these two modalities, we measure local visual motion 
at the spatial positions and time steps specified by the instrument trajectory, placing 
trajectory conditions and generated motion in a common displacement representation.

Let \(\bar{p}_\tau\) denote a trajectory point in pixel coordinates and 
\(\delta_\tau=\bar{p}_\tau-\bar{p}_{\tau-1}\) its displacement, with 
\(\bar{p}_0\) corresponding to the last observed instrument tip. We estimate dense optical 
flow \(F_\tau\in\mathbb{R}^{H\times W\times 2}\) between consecutive video frames, using 
the last observed frame as the starting frame. The local motion response is
\begin{equation}
    r_\tau
    =
    \frac{1}{|\Omega_\tau|}
    \sum_{x\in\Omega_\tau}
    F_\tau(x),
\end{equation}
where \(\Omega_\tau\) is a fixed-size square region centered at \(\bar{p}_\tau\). 
This associates each trajectory step with a local visual-motion measurement.

We introduce two complementary metrics: TrajAlign measures directional
agreement, while TrajGain measures the relative projected response:
\begin{equation}
\begin{gathered}
    \operatorname{TrajAlign}
    =
    \frac{1}{|\mathcal{M}|}
    \sum_{\tau\in\mathcal{M}}
    \frac{r_\tau^\top\delta_\tau}
         {\|r_\tau\|_2\|\delta_\tau\|_2},
    \\
    \operatorname{TrajGain}
    =
    \frac{\sum_{\tau\in\mathcal{M}}r_\tau^\top\delta_\tau}
         {\sum_{\tau\in\mathcal{M}}\|\delta_\tau\|_2^2}.
    \label{eq:trajectory_motion_metrics}
\end{gathered}
\end{equation}
Here, $\mathcal{M}$ contains steps with nonzero trajectory displacement;
a zero motion response contributes zero to TrajAlign.
TrajAlign approaches one for directionally aligned motion, while
TrajGain values below, equal to, or above one indicate attenuated,
matched, or amplified projected responses, respectively.

\begin{table*}[t]
\centering
\caption{
Comparison with video-only, trajectory-only, and joint prediction
methods on the complete official test set.
Type: V = video-only; T = trajectory-only; J = joint prediction.
TrajAlign and TrajGain values closer to 1 indicate better directional
alignment and motion amplitude matching, respectively.
Ours (w/o visual feedback) retains both training objectives,
but prevents the visual prediction loss from updating
the trajectory predictor.
}
\label{tab:main_results}
\setlength{\tabcolsep}{3pt}
\renewcommand{\arraystretch}{1.0}
\small
\begin{tabular*}{\textwidth}{@{\extracolsep{\fill}}lccrrrrrrr@{}}
\toprule
Method & Type & Venue
& PSNR $\uparrow$
& SSIM $\uparrow$
& LPIPS $\downarrow$
& ADE $\downarrow$
& FDE $\downarrow$
& TrajAlign $\uparrow$
& TrajGain $\uparrow$ \\
\midrule

Cosmos-H Predict \citep{he2025cosmos} & V & arXiv'25
& 21.0963 & \textbf{0.7046} & \textbf{0.1959}
& -- & -- & -- & -- \\

iVideoGPT \citep{wu2024ivideogpt} & V & NeurIPS'24
& 20.1455 & 0.6379 & 0.4408
& -- & -- & -- & -- \\

SVD XT1.1 \citep{blattmann2023stable} & V & arXiv'23
& 20.4820 & 0.6966 & 0.2185
& -- & -- & -- & -- \\

\midrule

PECNet \citep{mangalam2020not} & T & ECCV'20
& -- & -- & --
& 20.4500 & 36.9651 & -- & -- \\

MID \citep{gu2022stochastic} & T & CVPR'22
& -- & -- & --
& 27.8813 & 48.2970 & -- & -- \\

LED \citep{mao2023leapfrog} & T & CVPR'23
& -- & -- & --
& 19.1412 & 34.4310 & -- & -- \\

\midrule

VideoVLA \citep{shen2026videovla} & J & NeurIPS'25
& 20.6212 & 0.7020 & 0.2809
& 24.7821 & 44.6860 & 0.3523 & 0.1524 \\

Cosmos-Predict2.5 \citep{ali2025world} & J & arXiv'25
& 20.4383 & 0.6741 & 0.2123
& 27.9646 & 40.8336 & 0.0507 & 0.0066 \\

TSWAM \citep{huang2026towards} & J & MICCAI'26
& \textbf{21.6248} & 0.6943 & 0.5107
& 18.5450 & 33.6825 & 0.0643 & -0.0008 \\

V-JEPA2 \citep{assran2025v} & J & arXiv'25
& 21.2846 & 0.6849 & 0.5352
& 19.6068 & 35.4211 & -0.0311 & 0.0034 \\

\midrule

Ours (w/o visual feedback) & J & --
& 20.6975 & 0.6843 & 0.2023
& 18.7564 & 33.1488 & 0.4015 & 0.3625 \\

\textbf{Ours} & J & --
& 20.6691 & 0.6844 & 0.2042
& \textbf{18.5316} & \textbf{32.4472}
& \textbf{0.4110} & \textbf{0.3934} \\

\bottomrule
\end{tabular*}

\end{table*}

\subsection{Joint Training Strategy}

We first train the trajectory-conditioning modules using ground-truth
trajectories and future videos, with the trajectory predictor and
pretrained video backbone fixed. We then use predicted trajectories
as conditions and jointly optimize the predictor and conditioning
modules through
\begin{equation}
    \mathcal{L}_{\mathrm{joint}}
    =
    \mathcal{L}_{\mathrm{video}}
    +
    \lambda_{\mathrm{traj}}\mathcal{L}_{\mathrm{traj}},
    \label{eq:joint_objective}
\end{equation}
where $\mathcal{L}_{\mathrm{video}}$ is the generator's native
flow-matching loss and $\mathcal{L}_{\mathrm{traj}}$ supervises
trajectory positions, displacements, and the final endpoint.
The differentiable conditioning pathway allows visual prediction
gradients to update the trajectory predictor alongside direct
trajectory supervision. The detailed training procedure and loss
definition are provided in Supplementary Sec.~\ref*{app:joint_training}.

\section{Experiments}

\subsection{Experimental Setup}

\textbf{(a) Datasets and Prediction Protocol.}
We conduct experiments using a multi-source version of
SurgWMBench~\citep{liu2026surgwmbench}, comprising annotated
surgical clips from SAR-RARP50 \citep{psychogyios2023sar}, SurgVU \citep{zia2025surgical}, and Cholec80 \citep{twinanda2016endonet}.
The dataset covers diverse instrument motions, including needle
insertion and extraction during suturing, as well as tissue cutting.
It contains 3,044 clips, divided into 2,024 training, 469 validation,
and 551 test clips, with the test set covering 56 source videos.
Clips from the same source video are kept within the same split.

Each sample consists of 20 frames with corresponding two-dimensional instrument-tip coordinates. We use the first five frames and their coordinates as observations and predict the subsequent fifteen frames and tip positions. Images are resized to \(288\times512\), and coordinates are normalized by image width and height. At inference, the model receives only the observed frames and historical coordinates; future frames and trajectories are used exclusively for evaluation.

\textbf{(b) Evaluation Metrics.}
Following SurgWMBench~\citep{liu2026surgwmbench},
we evaluate visual prediction using PSNR, SSIM, and LPIPS,
and trajectory prediction using ADE and FDE.
We additionally use TrajAlign and TrajGain as defined in Eq.~\ref{eq:trajectory_motion_metrics} to measure
directional consistency and relative response strength,
both for trajectory following and paired causal responses.
Detailed evaluation procedures and settings are provided in
Supplementary Sec.~\ref*{app:evaluation_details}.

\textbf{(c) Implementation Details.}
We train each of the two stages for 20 epochs using AdamW with
a batch size of 8, setting $\lambda_{\mathrm{traj}}=0.05$
during joint training. Detailed optimization, architecture,
and optical-flow settings are provided in
Supplementary Sec.~\ref*{app:implementation_details}.

\begin{table*}[t]
\centering
\caption{Component ablation on official test set.
All settings use joint training. S: Spatial Motion Encoding;
A: Appearance-Guided Trajectory Injection;
T: Response-Guided Temporal Alignment.
Disabling T uses ordinary contiguous temporal grouping
with learnable within-group weights.}
\label{tab:component_ablation}

\small
\setlength{\tabcolsep}{3pt}
\renewcommand{\arraystretch}{1.0}
\begin{tabular*}{\textwidth}{@{\extracolsep{\fill}}cccrrrrrrr@{}}
\toprule
S & A & T
& PSNR $\uparrow$
& SSIM $\uparrow$
& LPIPS $\downarrow$
& ADE $\downarrow$
& FDE $\downarrow$
& TrajAlign $\uparrow$
& TrajGain  $\uparrow$  \\
\midrule
-- & -- & --
& 20.3806 & 0.6742 & 0.2101
& 18.6104 & 32.6013 & 0.3259 & 0.3199 \\

$\checkmark$ & -- & --
& 20.4556 & 0.6776 & 0.2077
& 19.5238 & 34.2006 & 0.3354 & 0.3624 \\

-- & $\checkmark$ & --
& 20.5900 & 0.6807 & 0.2050
& 18.6712 & 32.7070 & 0.3700 & 0.3721 \\

-- & -- & $\checkmark$
& 20.3761 & 0.6739 & 0.2102
& 18.5983 & 32.5868 & 0.3271 & 0.3168 \\
\midrule
$\checkmark$ & $\checkmark$ & --
& \textbf{20.7257} & \textbf{0.6855} & \textbf{0.2015}
& 18.6593 & 32.7126 & 0.3888 & 0.3764 \\

$\checkmark$ & -- & $\checkmark$
& 20.4328 & 0.6758 & 0.2085
& 18.6400 & 32.6783 & 0.3591 & 0.3290 \\

-- & $\checkmark$ & $\checkmark$
& 20.6617 & 0.6841 & 0.2030
& 18.7298 & 33.0992 & 0.3865 & 0.3390 \\
\midrule
$\checkmark$ & $\checkmark$ & $\checkmark$
& 20.6691 & 0.6844 & 0.2042
& \textbf{18.5316} & \textbf{32.4472}
& \textbf{0.4110} & \textbf{0.3934} \\
\bottomrule
\end{tabular*}

\end{table*}

\subsection{Comparison with State-of-the-Art}

As shown in \autoref{tab:main_results}, we compare our framework with video-only, trajectory-only,
and joint prediction methods to assess individual prediction
quality and visual--trajectory consistency.
We also include a variant without visual feedback to isolate
its contribution to trajectory learning.

Against single-task baselines, our framework achieves higher
PSNR and lower LPIPS than iVideoGPT and SVD, although
Cosmos-H Predict remains stronger across all three visual metrics.
Meanwhile, our method outperforms all trajectory-only baselines,
reducing ADE and FDE by 3.18\% and 5.76\%, respectively,
relative to LED.

Among existing joint prediction baselines, our framework achieves
the lowest ADE, FDE, and LPIPS, together with the highest
TrajAlign (0.4110) and the TrajGain closest to unity (0.3934).
Its ADE is nearly tied with TSWAM, while its FDE is 3.67\% lower.
TSWAM and V-JEPA2 achieve higher PSNR but substantially lower
motion-consistency scores, showing that visual reconstruction
quality alone does not ensure agreement with predicted trajectories.

The variant without visual feedback retains the same architecture
and both training objectives, but prevents the visual loss from
updating the trajectory predictor.
Enabling this feedback reduces ADE and FDE by 1.20\% and 2.12\%,
respectively, improves TrajAlign, and brings TrajGain closer to unity,
while slightly worsening PSNR and LPIPS.
This controlled comparison supports a modest benefit of visual
supervision for trajectory prediction and visual--trajectory consistency.

\subsection{Ablation Study}
\autoref{tab:component_ablation} compares all eight combinations
of Spatial Motion Encoding (S),
Appearance-Guided Trajectory Injection (A),
and Response-Guided Temporal Alignment (T) under joint training.
Adding A alone improves visual quality, TrajAlign, and TrajGain,
with a small increase in trajectory errors.
Adding S alone also improves visual and motion-consistency metrics
but increases ADE and FDE.
Using T alone yields little change relative to ordinary contiguous
temporal grouping with learnable within-group weights.

Combining S and A achieves the best visual metrics.
Further incorporating T increases TrajAlign from 0.3888 to 0.4110
and TrajGain from 0.3764 to 0.3934,
corresponding to relative improvements of 5.70\% and 4.53\%.
ADE and FDE decrease by 0.68\% and 0.81\%, respectively,
alongside a small decline in visual metrics.
These results suggest that response-guided temporal alignment
is most beneficial when combined with spatial motion encoding
and appearance-guided trajectory injection.
The full model achieves the lowest trajectory errors
and the strongest visual--trajectory consistency
among the evaluated configurations.

\begin{figure*}[t]
    \centering
    \includegraphics[width=0.95\textwidth]{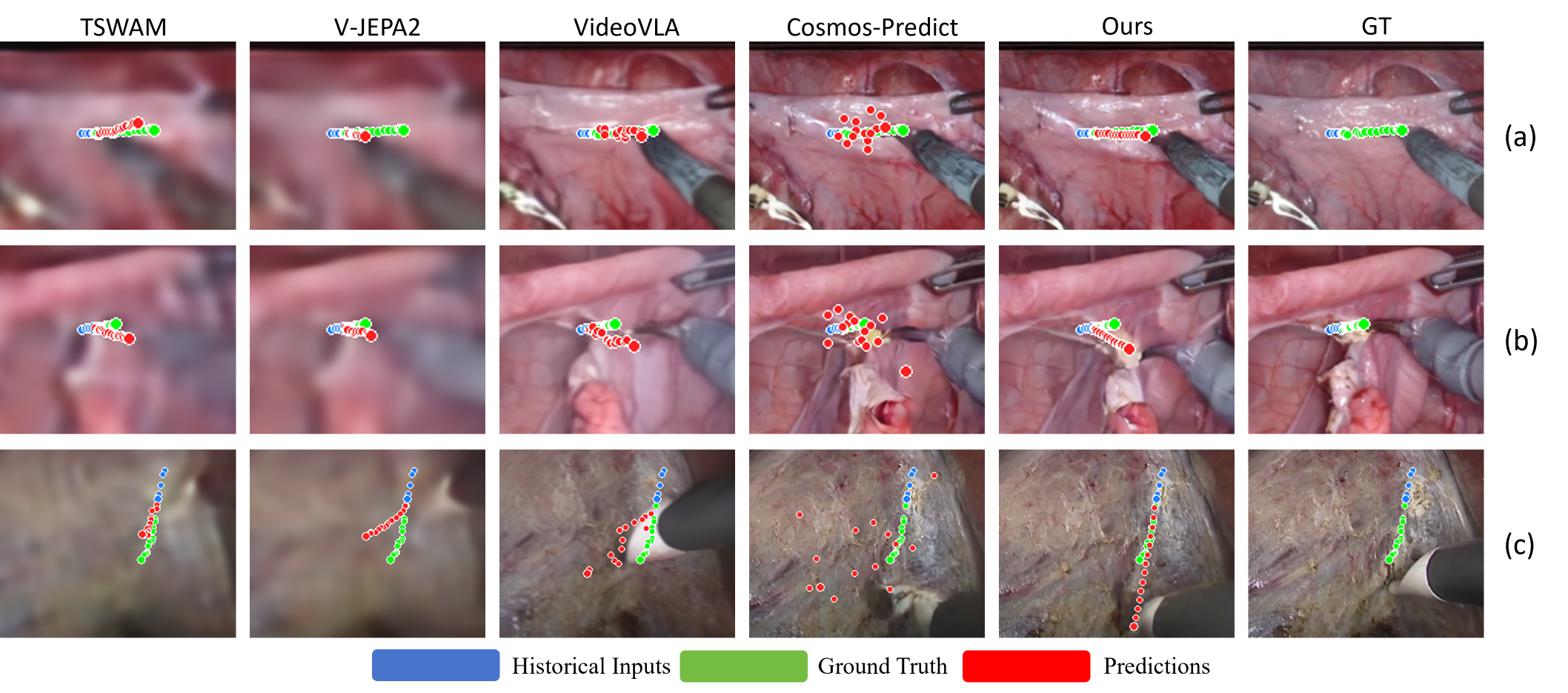}
    
    \caption{
    Qualitative comparison under
    (a) normal joint prediction,
    (b) $30^\circ$ trajectory rotation, and
    (c) $2\times$ displacement scaling.
    Blue, green, and red points indicate historical positions,
    factual future positions, and predicted or intervened trajectories,
    respectively.
    Ground-truth frames provide factual references.
    }
    \label{fig:qualitative_results}
    
\end{figure*}

\subsection{Trajectory Conditioning Ablation}
\label{sec:conditioning_ablation}

We compare predicted, missing, and temporally shuffled trajectory
conditions to examine their effects on image fidelity and
visual--trajectory consistency. The observed history and initial
generation noise are fixed across conditions.
Missing conditioning removes the predicted future trajectory
from the video conditions, while shuffling temporally permutes
the predicted positions. The predicted and missing conditions
are evaluated using the original predicted trajectory and its
local measurement regions; the shuffled condition is evaluated
using the shuffled trajectory and its corresponding regions.

\begin{table}[!htb]
\centering
\caption{Trajectory-conditioning ablation with fixed history and initial noise. Predicted uses the predicted plan; Missing removes it; Shuffled permutes its temporal order. TrajGain closer to one indicates better motion-amplitude matching.}
\label{tab:action_response}
\small
\setlength{\tabcolsep}{4pt}
\renewcommand{\arraystretch}{1.0}
\begin{tabular*}{\linewidth}{@{\extracolsep{\fill}}lrrr@{}}
\toprule
Metric & Predicted & Missing & Shuffled \\
\midrule
PSNR $\uparrow$ & \textbf{20.6691} & 20.4484 & 20.6555 \\
SSIM $\uparrow$ & \textbf{0.6844} & 0.6783 & 0.6843 \\
LPIPS $\downarrow$ & \textbf{0.2042} & 0.2092 & 0.2045 \\
TrajAlign $\uparrow$ & \textbf{0.4110} & 0.2984 & 0.0435 \\
TrajGain $\uparrow$ & \textbf{0.3934} & 0.3012 & 0.0098 \\
\bottomrule
\end{tabular*}
\end{table}

As shown in \autoref{tab:action_response}, providing the predicted
trajectory improves all three visual-quality metrics over missing
conditioning and increases TrajAlign and TrajGain by 0.1126
and 0.0922, respectively.
Temporally shuffled conditioning retains similar image fidelity
but substantially reduces agreement with the supplied trajectory:
TrajAlign falls to 0.0435 and TrajGain to 0.0098.
These results show that image fidelity and trajectory consistency
capture distinct properties. They also demonstrate that the
predicted trajectory and its temporal order contribute to
generating visual motion consistent with the plan.

\subsection{Visual--Trajectory Causal Response Analysis}

We examine whether trajectory conditioning has a measurable and
directionally consistent causal influence on future visual dynamics.
We conduct paired trajectory interventions on 64 randomly sampled
non-training clips. For each clip, we independently apply four
rotations ($\pm30^\circ$ and $\pm60^\circ$) and four displacement
scales ($0$, $0.5$, $1.5$, and $2$), anchored at the last observed
instrument-tip position. Each intervention is applied to the
original trajectory and compared with the unmodified condition;
rotations and scaling are tested separately. All eight comparisons
are repeated with three sampling seeds per clip. Within each pair,
only the trajectory supplied to the spatial conditioning pathway
changes; the observed history, initial noise, model parameters,
and global trajectory condition remain fixed.

At each future step, we measure both generated videos over the
same pixels, using the union of local regions around the original
and intervened trajectory positions. This captures motion near
both positions without changing the measurement region between
outputs. Let $r_\tau^{(a)}$ and $r_\tau^{(b)}$ denote the mean
optical-flow vectors in this shared region, and let
$\delta_\tau^{(a)}$ and $\delta_\tau^{(b)}$ denote the corresponding
consecutive-step trajectory displacements. We compute
$\Delta r_\tau = r_\tau^{(b)} - r_\tau^{(a)}$ and
$\Delta\delta_\tau = \delta_\tau^{(b)} - \delta_\tau^{(a)}$,
representing the induced change in local visual motion and the
requested change in trajectory motion, respectively.
Substituting these differences into the TrajAlign and TrajGain
formulas yields $\mathrm{TrajAlign}_{\Delta}$ and
$\mathrm{TrajGain}_{\Delta}$, which quantify the directional
consistency and relative projected magnitude of the induced response.

To quantify uncertainty, we resample source-video groups with
replacement and recompute the mean response 10,000 times.
The 2.5th and 97.5th percentiles give the 95\% confidence interval,
while grouping preserves dependence between clips from the same video.

\begin{table}[!htb]
\centering
\caption{Paired causal responses. Means and 95\% confidence
intervals are computed using 10,000 bootstrap resamples
grouped by source video.}
\label{tab:paired_causal_response}
\setlength{\tabcolsep}{4pt}
\renewcommand{\arraystretch}{1.15}
\resizebox{\linewidth}{!}{
\begin{tabular}{lccc}
\toprule
Metric & Interventions & Mean & 95\% CI \\
\midrule
$\mathrm{TrajAlign}_{\Delta}$
& Rotations
& 0.4600
& [0.4338, 0.4853] \\
$\mathrm{TrajGain}_{\Delta}$
& Rotations and scales
& 0.3717
& [0.3209, 0.4173] \\
\bottomrule
\end{tabular}
}

\end{table}

As shown in \autoref{tab:paired_causal_response},
$\mathrm{TrajAlign}_{\Delta}$ reaches 0.4600, with its confidence
interval entirely above zero, indicating that induced visual
motion changes generally follow the requested trajectory changes.
$\mathrm{TrajGain}_{\Delta}=0.3717$ indicates an average projected
response of approximately 37\% of the trajectory displacement
change, revealing a positive but attenuated response.
These paired measurements provide evidence that spatial trajectory
conditioning causally influences future visual dynamics and
quantify the direction and strength of this influence.
Complementary conditioning \mbox{ablations} in
Sec.~\ref{sec:conditioning_ablation} examine how removing
or temporally shuffling trajectory conditions affects image
fidelity and motion consistency.

\subsection{Qualitative Analysis}
\label{sec:qualitative}

\autoref{fig:qualitative_results} compares joint predictions
under three trajectory settings.
Under normal prediction in \autoref{fig:qualitative_results}(a),
our method preserves instrument structure and tissue appearance
while producing trajectories that closely follow the ground truth.
The baseline outputs exhibit varying degrees of visual blur
or trajectory deviation.
Our predictions combine visual fidelity with a coherent
correspondence between instrument position and predicted trajectory.

\autoref{fig:qualitative_results}(b) and (c) examine responses
to a $30^\circ$ trajectory rotation and $2\times$ displacement scaling,
respectively.
In the rotation example, the generated instrument position
is consistent with the redirected trajectory.
In the scaling example, the instrument position follows
the extended trajectory toward its endpoint.
Several baseline outputs remain less consistent with their
modified trajectory conditions.
Together, these examples illustrate how trajectory conditioning
shapes the direction and spatial extent of future instrument motion,
complementing the quantitative response analysis.

\section{Conclusion}
We presented a joint visual--trajectory prediction framework
for surgical motion planning that connects predicted instrument
trajectories to future visual dynamics through spatial motion
encoding, response-guided temporal alignment, and
appearance-guided injection.
Joint training enables visual supervision to improve trajectory
learning, yielding better trajectory accuracy and
visual--trajectory consistency while maintaining competitive
visual quality.
Through TrajAlign, TrajGain, and controlled paired interventions,
we quantify the directional consistency and relative strength
of visual responses to trajectory changes.
These results provide evidence that trajectory conditioning
causally influences local future visual dynamics, supporting
the study of instrument motion and its predicted visual consequences.
Together, the framework and evaluation protocol provide a foundation
for studying candidate instrument trajectories and their associated
visual consequences in surgical motion planning.

\section*{LLM Usage Statement}
The authors used ChatGPT (OpenAI) solely for language
editing of the manuscript, including grammar correction
and improvements to clarity and readability.
All suggested edits were reviewed and revised by the
authors, who take full responsibility for the final
content of the paper.

{\small
\interlinepenalty=10000
\pdfbookmark[1]{References}{references}
\bibliographystyle{ieeenat_fullname}
\bibliography{references}
}

\onecolumn
\appendix
\setcounter{equation}{0}
\setcounter{table}{0}
\renewcommand{\theequation}{S\arabic{equation}}
\renewcommand{\thetable}{S\arabic{table}}
\renewcommand{\theHequation}{S\arabic{equation}}
\renewcommand{\theHtable}{S\arabic{table}}
\pdfbookmark[1]{Supplementary Material}{supplement}
\begin{center}
{\Large\bfseries Supplementary Material\par}
\end{center}
\noindent
This supplementary material provides the implementation and evaluation details supporting the main paper. Sections~\ref{app:trajectory_prediction} and~\ref{app:joint_training} describe the trajectory predictor and joint training procedure. Sections~\ref{app:evaluation_details} and~\ref{app:implementation_details} document the evaluation protocol and implementation settings. Sections~\ref{app:baseline_adaptations} and~\ref{app:component_ablation_definitions} explain baseline adaptations and component switches, and Section~\ref{app:ethics} summarizes data ethics and intended use.
\section{Trajectory Predictor}
\label{app:trajectory_prediction}

The trajectory predictor takes historical instrument-tip coordinates
$Q^{\mathrm h}=(q_1,\ldots,q_{T_{\mathrm h}})$ as input, where
$q_t\in\mathbb{R}^2$ contains horizontal and vertical positions normalized
by image width and height, respectively. It predicts
$T_{\mathrm f}$ future tip positions using only these historical
coordinates.

\paragraph{Historical motion representation.}
We represent each observation using its absolute position, position
relative to the last observation, displacement, and displacement change:
\begin{equation}
    u_t
    =
    [q_t,\;q_t-q_{T_{\mathrm h}},\;v_t,\;a_t]
    \in\mathbb{R}^{8},
    \label{eq:historical_motion_descriptor}
\end{equation}
where $v_t=q_t-q_{t-1}$ for $t\geq 2$ and
$a_t=v_t-v_{t-1}$ for $t\geq 3$.
We set $v_1=0$ and $a_1=a_2=0$.
An MLP projects these descriptors into motion tokens.
The tokens are combined with learnable temporal embeddings and
processed by a Transformer encoder.

\paragraph{Future trajectory prediction.}
A Transformer decoder uses learnable future queries to attend to the
encoded history and produce future motion features $z_\tau$.
A prediction head $g_\psi$ maps each feature to a bounded displacement:
\begin{equation}
    \hat d_\tau
    =
    \delta_{\max}\tanh\!\left(g_\psi(z_\tau)\right),
    \qquad
    \hat p_\tau
    =
    q_{T_{\mathrm h}}
    +
    \sum_{j=1}^{\tau}\hat d_j,
    \qquad
    \tau=1,\ldots,T_{\mathrm f},
    \label{eq:future_trajectory_reconstruction}
\end{equation}
where $\delta_{\max}$ bounds each displacement component in normalized
image coordinates. Accumulating the predicted displacements yields
the future trajectory
$\hat P=(\hat p_1,\ldots,\hat p_{T_{\mathrm f}})$.
This trajectory is subsequently encoded into video conditions.
During joint training, gradients from both the trajectory objective
and the video prediction objective update the predictor through this
differentiable computation.

\section{Joint Training Details}
\label{app:joint_training}

We train the framework in two stages: trajectory-conditioning training
and joint visual--trajectory training.

\paragraph{Trajectory-conditioning training.}
In the first stage, we train the spatial trajectory-conditioning
modules using paired ground-truth trajectories and future videos.
The trajectory predictor and the inherited video backbone remain fixed.
Ground-truth trajectories are processed by the spatiotemporal
trajectory encoder and appearance-guided injection modules to
condition future video prediction. These modules are optimized using
the generator's native flow-matching objective
$\mathcal{L}_{\mathrm{video}}$, establishing the correspondence
between trajectory conditions and future visual dynamics.

\paragraph{Joint visual--trajectory training.}
In the second stage, we replace the ground-truth trajectory condition
with the predicted trajectory
$\hat P=f_\psi(Q^{\mathrm h})$.
We jointly optimize the trajectory predictor and trajectory-conditioning
modules while keeping the inherited video backbone fixed.
The joint objective in main-paper Eq.~\ref*{eq:joint_objective} combines
$\mathcal{L}_{\mathrm{video}}$ with the trajectory loss
\begin{equation}
    \mathcal{L}_{\mathrm{traj}}
    =
    \operatorname{MAE}(\hat P,P^\ast)
    +
    \frac{1}{2}
    \operatorname{MAE}(\Delta\hat P,\Delta P^\ast)
    +
    \frac{1}{2}
    \operatorname{MAE}(\hat p_{T_{\mathrm f}},p^\ast_{T_{\mathrm f}}),
    \label{eq:trajectory_training_loss}
\end{equation}
where $P^\ast$ is the ground-truth future trajectory,
$\Delta P$ contains differences between consecutive future positions,
and $\operatorname{MAE}$ averages absolute errors over all entries.
The three terms supervise future positions, inter-step displacements,
and the final endpoint, respectively.
The coefficient $\lambda_{\mathrm{traj}}$ balances trajectory
and video supervision.

\paragraph{Visual feedback to trajectory learning.}
The predicted trajectory remains differentiable throughout spatial
motion encoding, temporal alignment, and appearance-guided injection.
Consequently, gradients from $\mathcal{L}_{\mathrm{video}}$ propagate
through the video generator and conditioning modules to the trajectory
predictor. Its parameters are therefore updated by both direct
trajectory supervision and the effect of its predictions on future
video prediction.

\section{Evaluation Details}
\label{app:evaluation_details}

\paragraph{Video and trajectory prediction.}
PSNR, SSIM, and LPIPS are computed over the fifteen predicted
frames at a resolution of $288\times512$ and averaged across
frames and test samples.
Average Displacement Error (ADE) measures the mean Euclidean
distance between predicted and ground-truth instrument-tip
positions over the prediction horizon.
Final Displacement Error (FDE) measures this distance at the
final prediction step.
Both trajectory errors are reported in pixels at the
evaluation resolution.

\paragraph{Visual--trajectory evaluation.}
We apply the TrajAlign and TrajGain definitions from the
methodology in two settings.
For trajectory following, we compare local visual motion
in generated videos with the corresponding trajectory
displacements.
For paired causal responses, we instead compare the changes
in local visual motion with the changes in trajectory
displacement under controlled interventions, denoting these
scores as $\mathrm{TrajAlign}_{\Delta}$ and
$\mathrm{TrajGain}_{\Delta}$.
Higher alignment scores indicate stronger directional agreement.
Gain values closer to one indicate better matching of the
projected response magnitude to the corresponding trajectory
displacement; negative values indicate an opposing response,
values between zero and one indicate attenuation,
and values above one indicate amplification.

\section{Implementation Details}
\label{app:implementation_details}

\paragraph{Optimization.}
The trajectory-conditioning stage and the joint prediction stage
are each trained for 20 epochs using AdamW with a batch size of 8.
The learning rate is $10^{-4}$ for the trajectory-conditioning
modules and $5\times10^{-6}$ for the trajectory predictor during
joint training. We use linear warm-up over the first 8\% of
optimization steps, followed by cosine decay to $10^{-6}$.
Weight decay is set to zero, and the gradient norm is clipped
to 1.0. The trajectory loss weight is fixed at
$\lambda_{\mathrm{traj}}=0.05$ following initial gradient-norm
calibration. Trajectory conditions are dropped with probability
0.1 during training. Each run uses a single NVIDIA RTX PRO 6000
Blackwell GPU with 96\,GB of memory.

\paragraph{Conditioning architecture.}
The spatial conditioning features have 128 channels.
Gaussian kernels use a standard deviation of 24 pixels at the
$288\times512$ reference resolution. When mapped to feature grids,
the kernel scale is adjusted separately along the horizontal and
vertical axes. Local appearance features are sampled from a
$3\times3$ neighborhood around the last observed instrument-tip
position. Residual conditions are injected into future latent
slots at four layers distributed across the video backbone.

\paragraph{Optical-flow settings.}
For visual--trajectory evaluation, we estimate dense optical flow
using the Farneb\"ack method. Local motion is measured within
square regions with a half-width of 24 pixels at the
$288\times512$ evaluation resolution.

\section{Baseline Adaptations}
\label{app:baseline_adaptations}

We adapt the comparison methods to the five-observation,
fifteen-step surgical prediction task.
Video-only methods receive historical RGB frames,
trajectory-only methods receive historical tip coordinates,
and joint methods receive both.
All methods are evaluated on the same 551 test clips.
Table~\ref{tab:baseline_adaptations} summarizes their
task-specific adaptations and trainable components.

\paragraph{Resolution and conditioning.}
iVideoGPT, VideoVLA, TSWAM, and V-JEPA2 produce
$256\times256$ frames, which are resized to the common
$288\times512$ evaluation resolution.
Cosmos-H Predict and Cosmos-Predict2.5 use fixed zero
text contexts, while VideoVLA uses the constant prompt
``A surgical endoscopic video.''
Inference uses historical observations only.

\paragraph{Training and model selection.}
Each trainable stage uses a twenty-epoch budget.
LED trains its denoiser and initializer in separate stages;
TSWAM and V-JEPA2 separately train their RGB decoders
before joint prediction training.
Checkpoints are selected using a fixed set of 64 validation
clips: maximum PSNR for video-only methods, minimum ADE
for trajectory-only methods, minimum joint validation loss
for VideoVLA and Cosmos-Predict2.5, and
$\mathrm{MSE}_{\mathrm{pixel}}+10^{-6}\mathrm{ADE}_{\mathrm{px}}$
for TSWAM and V-JEPA2.
Test evaluation uses one prediction per clip without
ground-truth-based candidate selection.

{
\small
\setlength{\tabcolsep}{4pt}
\renewcommand{\arraystretch}{1.15}
\begin{longtable}{
@{}
>{\raggedright\arraybackslash}p{0.18\textwidth}
>{\raggedright\arraybackslash}p{0.51\textwidth}
>{\raggedright\arraybackslash}p{0.26\textwidth}
@{}
}
\caption{Task adaptations of the comparison baselines.
The table describes the implementations evaluated in this study.}
\label{tab:baseline_adaptations}\\
\toprule
Method & Task adaptation & Training configuration \\
\midrule
\endfirsthead

\multicolumn{3}{l}{\tablename~\thetable\ (continued)}\\
\toprule
Method & Task adaptation & Training configuration \\
\midrule
\endhead

\bottomrule
\endfoot

\multicolumn{3}{@{}l}{\textbf{Video-only methods}}\\
\addlinespace[3pt]

Cosmos-H Predict
&
The released surgical video predictor is conditioned on five
historical frames, without a trajectory head or trajectory loss.
&
Attention LoRA with rank 16; frozen pretrained base and VAE;
native flow-matching objective.
\\
\addlinespace[4pt]

iVideoGPT
&
The action-free pretrained model is adapted to five-frame
context and fifteen-frame autoregressive prediction.
&
Pretrained Transformer fine-tuning with token
cross-entropy; frozen tokenizer.
\\
\addlinespace[4pt]

SVD XT1.1
&
The input convolution is expanded to accept five historical
latent maps. Historical CLIP embeddings are averaged
to provide image conditioning.
&
Expanded input convolution and rank-16 attention LoRA;
frozen VAE and CLIP encoder; native EDM objective.
\\
\midrule

\multicolumn{3}{@{}l}{\textbf{Trajectory-only methods}}\\
\addlinespace[3pt]

PECNet
&
Observation and prediction lengths are set to five and fifteen.
Endpoint-conditioned prediction is retained, with a self-only
social mask for independently tracked instruments.
&
The adapted model is trained from scratch using endpoint,
trajectory, and latent regularization losses.
\\
\addlinespace[4pt]

MID
&
A single-instrument history encoder conditions trajectory
diffusion. Predicted displacements are integrated into future
positions, without cross-sample social interactions.
&
The history encoder and diffusion model are trained
from scratch.
\\
\addlinespace[4pt]

LED
&
The denoiser and initializer are adapted to five observed and
fifteen future positions, with independent instrument tracks.
A predeclared candidate is used at evaluation.
&
The denoiser is trained first and then frozen
during initializer training.
\\
\midrule

\multicolumn{3}{@{}l}{\textbf{Joint prediction methods}}\\
\addlinespace[3pt]

VideoVLA
&
Robot actions are replaced by fifteen two-dimensional offsets
from the last observed tip position. Task-specific action
projections and historical-coordinate conditioning are added
while retaining joint video--action denoising.
&
Rank-16 attention/MLP LoRA and task adapters;
frozen pretrained base, VAE, and text encoder.
\\
\addlinespace[4pt]

Cosmos-Predict2.5
&
An MLP reads pooled history-only backbone features and
historical coordinates to predict future tip positions.
Video and trajectory prediction share trainable backbone
parameters; the trajectory output is not fed into video generation.
&
Rank-16 attention LoRA and a new trajectory head;
video flow-matching and trajectory MSE objectives.
\\
\addlinespace[4pt]

TSWAM
&
Frozen SurgMotion ViT-L features feed a temporal--spatial
joint prediction head and an RGB decoder.
Three-step predictions are rolled out five times.
&
An RGB decoder is trained first and frozen;
the joint prediction head is then trained.
\\
\addlinespace[4pt]

V-JEPA2
&
Frozen V-JEPA2 ViT-L features use the same joint-head and
RGB-decoder architectures as the TSWAM adaptation,
with the same three-step autoregressive rollout.
&
A separate RGB decoder and joint head are trained
using the same two-stage procedure as TSWAM.
\\

\end{longtable}
}

\section{Component Ablation Definitions}
\label{app:component_ablation_definitions}

The eight configurations in main-paper Table~\ref*{tab:component_ablation}
vary three operations: spatial motion-field encoding (S),
local appearance conditioning within trajectory injection (A),
and response-guided temporal alignment (T).
Numerical trajectory encoding, the inherited global trajectory
condition, and the joint training objective are retained
in all configurations.
\autoref{tab:component_switches} specifies the corresponding
switches.

\begin{table}[!htb]
\centering
\small
\caption{Definitions of the component switches.
Disabling a component changes its information contribution
or temporal correspondence while retaining the shared
prediction and residual-injection framework.}
\label{tab:component_switches}
\setlength{\tabcolsep}{4pt}
\renewcommand{\arraystretch}{1.2}
\begin{tabular}{
@{}
>{\raggedright\arraybackslash}p{0.12\textwidth}
>{\raggedright\arraybackslash}p{0.39\textwidth}
>{\raggedright\arraybackslash}p{0.44\textwidth}
@{}
}
\toprule
Component & Enabled & Disabled \\
\midrule

S
&
Encode the five-channel spatial motion field constructed
from trajectory positions and displacements.
&
Set the spatial motion field $S_\tau$ to zero before
convolutional encoding. Retain the convolutional module
and numerical trajectory encoding.
\\
\addlinespace[4pt]

A
&
Extract the local historical appearance descriptor
$b^{(l)}$ and combine it with aligned trajectory features.
&
Set $b^{(l)}$ to zero. Retain the aligned trajectory
features, residual projection, and injection into
future video features.
\\
\addlinespace[4pt]

T
&
Use the measured temporal support and response-based
priors, with learnable weights within the support.
&
Use contiguous groups $1$--$4$, $5$--$8$, $9$--$12$,
and $13$--$15$, with uniform initial priors and
learnable within-group weights.
\\

\bottomrule
\end{tabular}
\end{table}

\paragraph{Spatial and appearance ablations.}
The S switch controls the spatial motion-field contribution
within the trajectory encoder.
When S is disabled, the per-step feature becomes
$E_\tau=\operatorname{Conv}(0)
+\operatorname{Broadcast}(\operatorname{MLP}(a_\tau))$.
The convolutional layers, including their biases, are retained.
When A is disabled, the local appearance descriptor is set
to zero after projection, while the residual injection
continues to operate on the aligned trajectory features.

\paragraph{Ordinary temporal grouping.}
When T is disabled, we replace the measured support with
four non-overlapping groups,
$\mathcal{G}_1=\{1,\ldots,4\}$,
$\mathcal{G}_2=\{5,\ldots,8\}$,
$\mathcal{G}_3=\{9,\ldots,12\}$, and
$\mathcal{G}_4=\{13,\ldots,15\}$.
We set $M_{s\tau}=\mathbf{1}[\tau\in\mathcal{G}_s]$
and $\pi_{s\tau}=1/|\mathcal{G}_s|$ within each group.
The learnable logits are initialized to zero and optimized
using the same aggregation formula as the full model.

\paragraph{Configuration with all three components disabled.}
This configuration retains the trajectory predictor,
numerical trajectory encoding, ordinary temporal grouping,
residual injection, and inherited global trajectory
conditioning.
Both trajectory supervision and visual feedback remain active.
It therefore provides the reference configuration for
measuring the additional contributions of S, A, and T.

\section{Data Ethics and Intended Use}
\label{app:ethics}
This study uses existing SAR-RARP50~\citep{psychogyios2023sar}, SurgVU~\citep{zia2025surgical}, and Cholec80~\citep{twinanda2016endonet} data through the multi-source SurgWMBench~\citep{liu2026surgwmbench} protocol described in the main paper. It involves secondary analysis of existing datasets, with no new human-subject experiments or patient-data collection. The original data collection and associated ethics and consent procedures are those documented by the respective dataset providers; no new patient consent was collected for this secondary analysis.

The results concern offline prediction and evaluation on recorded surgical clips. They do not establish clinical safety or justify autonomous execution of predicted instrument motions. Any clinical use would require appropriate validation, oversight, and data-governance review.

\end{document}